\documentclass[11pt,a4paper]{article}
\usepackage[utf8]{inputenc}
\usepackage[T1]{fontenc}
\usepackage[english]{babel}
\usepackage{lmodern}
\usepackage{microtype}
\usepackage[margin=2.3cm]{geometry}
\usepackage{amsmath,amssymb,amsthm}
\usepackage{graphicx}
\usepackage{booktabs}
\usepackage{array}
\usepackage{xcolor}
\usepackage[numbers,sort&compress]{natbib}
\usepackage[colorlinks=true,linkcolor=blue!50!black,citecolor=blue!50!black,urlcolor=blue!50!black]{hyperref}
\graphicspath{{figures/}}
\newcommand{\status}[1]{\textcolor{red!60!black}{\textsc{[#1]}}}
\theoremstyle{plain}
\newtheorem{proposition}{Proposition}
\theoremstyle{definition}
\newtheorem{definition}{Definition}
\newtheorem{remark}{Remark}
\begin{document}
% ======================== COVER =====================================
\begin{titlepage}
\centering
\vspace*{2.6cm}
{\LARGE\bfseries An AI-Augmented Holistic Approach\\[4pt] to Building Maintenance\par}
\vspace{0.7cm}
{\normalsize Formalising a maintenance-plan restructuring method\\ derived from multi-site industrial practice\par}
\vspace{1.5cm}
{\large Nelson ATANGANA\par}
\vspace{0.3cm}
{\normalsize Methods \& Data Engineer\par}
{\normalsize VINCI Energies (Facilities Management), France\par}
\vspace{0.2cm}
{\small\href{mailto:nelson.atangana@vinci-energies.net}{\texttt{nelson.atangana@vinci-energies.net}}\par}
\vfill
\includegraphics[width=0.5\textwidth]{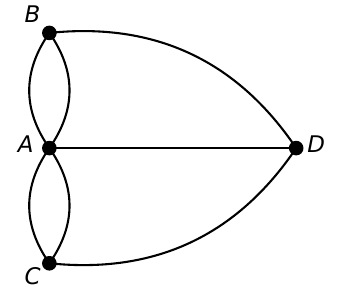}\par
\vspace{0.4cm}
{\small Figure 1. The graph of the seven bridges of Königsberg (Euler, 1736): four vertices, seven edges.\par}
\vfill
\end{titlepage}
\setcounter{figure}{1} % Figure 1 is the manually captioned Euler cover graphic
% ======================== ABSTRACT ==================================
\section*{Abstract}
In commercial buildings, the preventive maintenance plan is the artefact that turns knowledge of the technical asset base into scheduled interventions. Its quality depends on links that are rarely checked together: equipment, requirements, maintenance routines, assignments, occurrences and calendar. This paper formalises a maintenance-plan restructuring method developed and applied by the author across a portfolio of multi-technical commercial sites, with the assistance of large language models (LLMs). It does not claim a discovery; it provides a reproducible description of the method, states its assumptions and evaluates its verifiable components. We propose (i) a relational, temporal and traceable data model of the asset base; (ii) a definition of coverage based on required operations rather than on the number of assigned routines; (iii) a workload model distinguishing fixed and per-unit times; (iv) a mixed-integer linear programming (MILP) formulation of the calendar anchoring of plans, together with necessary feasibility conditions; (v) an explicit division of tasks between LLM assistance and deterministic computation. On an anonymised real schedule spanning 53 weeks, a simulated rebalancing of the anchors reduces the number of weeks outside the $[25;45]$~h management band from 24 to 1 at constant annual workload (about 1,800~h); the remaining week corresponds to an imposed load, consistent with a lower bound established in the paper. On 20 synthetic instances, the MILP solution reduces the weekly peak by 3.8~h on average compared with a greedy heuristic (paired Wilcoxon test, $p<10^{-5}$). The specific contribution of LLMs is not measured here; we propose a protocol to evaluate it.

\medskip
\noindent\textbf{Keywords:} building maintenance; preventive maintenance plan; asset coverage; periodic scheduling; mixed-integer linear programming; large language models; data governance; facility management.

\medskip
\noindent\textbf{Article type:} methodological paper based on industrial practice (\emph{design science}, \citealp{hevner2004}).
% ======================== 1 INTRODUCTION ============================
\section{Introduction}
Buildings account for about 30\% of final energy consumption worldwide \citep{iea2025}. A large part of their actual performance depends on technical systems -- ventilation, heating and cooling production, electrical distribution, water networks, fire safety -- whose service life is shorter than that of the building fabric and whose operation depends on their maintenance \citep{en13306}. In the commercial sector, this maintenance is overwhelmingly organised through \emph{preventive maintenance plans} configured in a computerised maintenance management system (CMMS).

A plan links an asset object (a piece of equipment, a list of equipment items or a location) to a maintenance \emph{routine}\footnote{We use ``routine'' for the French \emph{gamme de maintenance}: a structured set of operations, durations and frequencies, equivalent to a job plan or task list in other CMMS terminologies.} and to a calendar anchor that generates the occurrences of the year. Overall quality therefore depends on multiple links: an incomplete inventory produces uncovered equipment, an incorrect assignment produces fictitious coverage, a duration wrongly interpreted as per-unit overestimates the workload, and a concentrated calendar anchoring produces unmanageable weeks even when the annual total is correct. These defects are rarely visible when each plan is examined in isolation.

This is the meaning we give here to the term \emph{holistic}: a decision about a plan is assessed simultaneously for its effects on asset coverage, workload, calendar and traceability. The term does not denote a general philosophy of maintenance, but a requirement of consistency between four views of the same objects.

\paragraph{Why sustained operation matters.} Empirical work on building commissioning and retrocommissioning supports the need for continuing attention after initial performance improvements. In a study of eight large commercial buildings, \citet{bourassa2004persistence} reported that approximately 65\% of peak retrocommissioning savings persisted beyond four years. A subsequent field study of 28 buildings and 167 measures found an average savings persistence of 61\% at the end of its observation period, with substantial variation between buildings \citep{gunasingh2019persistence}. The Lawrence Berkeley National Laboratory guide to commissioning likewise emphasises monitoring and maintenance to sustain performance \citep{parrish2013commissioning}. These findings concern the persistence of energy savings after commissioning interventions; they do not measure a universal decline in overall building performance.

\begin{figure}[htbp]
\centering
\includegraphics[width=0.72\linewidth]{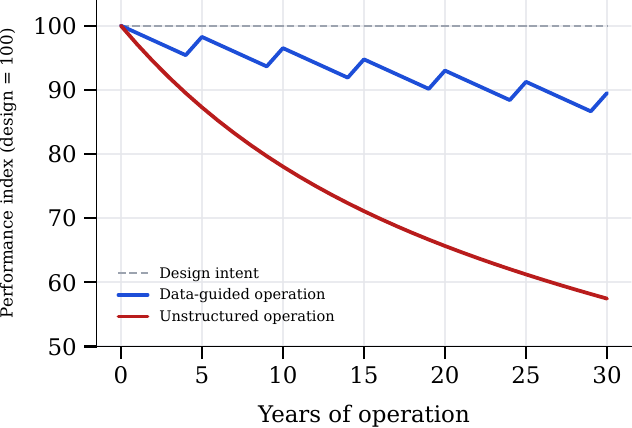}
\caption{Conceptual operational-performance trajectories by operating approach. \status{Illustrative diagram; not empirical data or a calibrated 30-year model}.}
\label{fig:trajectory}
\end{figure}

Figure~\ref{fig:trajectory} is a conceptual diagram. It contrasts a design-intent reference (dashed line), an illustrative trajectory under data-guided operation (blue) and a steeper illustrative trajectory under unstructured operation (red). The ordinate is an unspecified performance index, not measured energy savings or reliability, and the 30-year curves are not fitted to any empirical dataset. Their shapes and end values must therefore not be interpreted as quantitative predictions. The cited studies support the \emph{directional rationale} for ongoing operation and maintenance, not these particular curves.

\paragraph{Origin and nature of the work.} The method described was developed and applied by the author, a methods and data engineer at a facility management company, as part of a project to restructure the maintenance plans of a portfolio of commercial sites. It was supported by a multi-site template workbook and by structured instructions (\emph{prompts}) for an LLM assistant. This paper does not present a discovery. It follows the \emph{design science} approach \citep{hevner2004}: describe an artefact built to solve a real problem, formalise it, and evaluate what can be evaluated.

\paragraph{What is claimed, and what is not.} We claim: a reproducible formalisation of the method; explicit definitions and equations; simple, proven mathematical properties; an illustration on a real schedule; a synthetic evaluation of the scheduling component. We do not claim: a measurement of the contribution of LLMs, a statistical generalisation to other asset portfolios, or an effect on energy performance. Table~\ref{tab:evidence} specifies the status of each element.

\begin{table}[ht]
\centering\small
\caption{Levels of evidence of the elements presented.}
\label{tab:evidence}
\begin{tabular}{p{4.6cm} p{9.6cm}}
\toprule
Level & Elements \\
\midrule
Established results (literature) & reliability of series and parallel systems, common-cause failures, Transformer attention \\
Properties proven here & Propositions 1 to 3 (workload conservation, band feasibility, bound on the peak) \\
Proposed definitions & data model (§\ref{sec:model}), per-operation coverage (§\ref{sec:coverage}), workload (§\ref{sec:workload}), MILP formulation (§\ref{sec:sched}) \\
Field observations & scope and anomalies identified (§\ref{sec:field}); aggregated and anonymised data \\
Simulation on real data & rebalancing of the site A schedule (§\ref{sec:caseA}) \\
Synthetic simulations & benchmark of 20 instances (§\ref{sec:bench}) \\
Not evaluated & specific contribution of LLMs: proposed protocol (§\ref{sec:protocol}) \\
\bottomrule
\end{tabular}
\end{table}

\paragraph{Contributions.} \textbf{C1} -- a relational, temporal and traceable data model for maintenance plans (§\ref{sec:model}); \textbf{C2} -- a per-operation definition of coverage and a correspondence scale derived from practice (§\ref{sec:coverage}); \textbf{C3} -- a workload model and an exact formulation of calendar anchoring, with feasibility conditions (§\ref{sec:workload}--\ref{sec:sched}); \textbf{C4} -- an explicit allocation of responsibilities between LLM assistance, deterministic computation and the engineer, and a protocol for evaluating LLM assistance (§\ref{sec:ai}, §\ref{sec:protocol}).
% ======================== 2 RELATED WORK ============================
\section{Related work and positioning}
\label{sec:related}
\paragraph{Maintenance optimisation.} The literature on maintenance optimisation is extensive: replacement and inspection policies \citep{wang2002}, multi-component systems and grouping of interventions \citep{nicolai2008}, with a frequently noted gap between models and applications \citep{dekker1996}. The periodic maintenance problem, which consists in spreading interventions of given periodicity over time under capacity constraints, has been formalised as an integer program \citep{grigoriev2006}. Our formulation (§\ref{sec:sched}) is a variant adapted to the calendar configuration of commercial-building CMMSs.

\paragraph{Asset data.} The data requirements of facility management have been described in the BIM context \citep{becerik2012}, and several schemas structure the description of buildings and their equipment: IFC \citep{iso16739}, Brick \citep{balaji2016brick}, BOT \citep{rasmussen2021bot}. Knowledge graphs provide a general framework for representing typed entities and relations \citep{hogan2021}. Data quality is multidimensional (accuracy, completeness, consistency, traceability) \citep{wangstrong1996}. These works describe the asset base; they say little about the relationship between assets, requirements and scheduled plans.

\paragraph{LLMs and maintenance.} LLMs are based on the Transformer architecture \citep{vaswani2017}. Their tendency to produce plausible but unfounded statements is documented \citep{ji2023}, and retrieval-augmented generation (RAG) aims to ground answers in sources \citep{lewis2020,peng2024graphrag}. In facility management, \citet{buga2025} show that providing LLMs with structured information about the data improves query processing; \citet{sun2026omgpt} combine fine-tuning and a knowledge graph for operation and maintenance; \citet{bahr2024fmea} combine a graph and RAG for FMEA. These works address information retrieval and diagnostic support, not the construction or verification of maintenance plans.

\paragraph{Gap addressed.} To our knowledge, few works describe reproducibly the full chain \emph{inventory $\rightarrow$ requirements $\rightarrow$ coverage $\rightarrow$ workload $\rightarrow$ calendar anchoring $\rightarrow$ verification}, as practised in commercial-building CMMSs, or the role an LLM assistant can play in it without compromising traceability. This is the subject of this paper.
% ======================== 3 WHY HOLISTIC ============================
\section{Why a holistic approach}
\label{sec:holism}
\subsection{A historical intuition}
In 1736, Euler showed that it is impossible to cross each of the seven bridges of Königsberg exactly once \citep{euler1736}. He replaced the map with a graph of four vertices and seven edges (Figure~1, on the cover) and observed that all four vertices have odd degree, whereas such a walk requires at most two vertices of odd degree. The answer does not depend on any particular bridge: it depends on the structure of the connections. We use this episode as an illustration, not as a foundation: the justification of the approach rests on the interdependence properties that follow.

\subsection{Functional interdependencies}
Let $n$ components have reliabilities $R_i$ over a given period. Under the assumption of \emph{independent} failures, the reliabilities of a series and a parallel arrangement are \citep{rausand2004}:
\begin{equation}
R_{\text{series}}=\prod_{i=1}^{n}R_i\ \le\ \min_i R_i,\qquad R_{\text{parallel}}=1-\prod_{i=1}^{n}(1-R_i).
\end{equation}
A building combines both: two redundant pumps ($R=0.95$ each) reach $R=0.9975$ in parallel, but if they depend on the same power supply ($R_s=0.98$), the reliability of the function drops to $0.9975\times0.98\approx0.978$. The independence assumption is itself fragile: a common cause (power outage, fault in the shared controls) can affect both pumps simultaneously, as modelled for example by the $\beta$-factor \citep{rausand2004}. In all these cases, the criticality of a piece of equipment depends on its position in the functional network, not only on its own characteristics. A maintenance method that ignores these relationships, or does not make them explicit in the data, cannot take them into account.

\subsection{Data interdependencies}
The same structure appears in maintenance data: a plan may target a list that contains an item already targeted individually by another plan; a routine may be assigned to a location some of whose equipment does not fall within its scope; changing a calendar anchor moves hours from one week to another. These are the dependencies that the model in the next section makes explicit.
% ======================== 4 DATA MODEL ==============================
\section{Data model}
\label{sec:model}
\subsection{Entities and relations}
\begin{figure}[ht]
\centering
\includegraphics[width=0.85\linewidth]{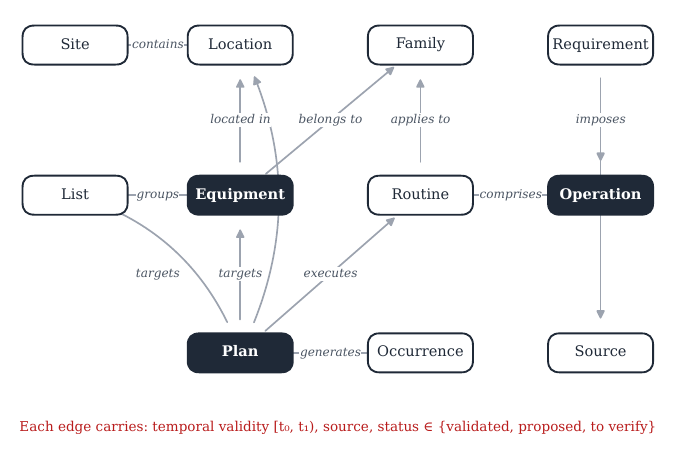}
\caption{Data model of the asset base and maintenance plans. \status{Proposed model}.}
\label{fig:onto}
\end{figure}

The asset base and its plans are represented by a typed directed graph $\mathcal{G}=(V,E,\tau_V,\tau_E)$ \citep{hogan2021}, whose entity and relation types are given in Figure~\ref{fig:onto} and Table~\ref{tab:rel}. The central entities are the \emph{equipment item}, the \emph{routine} and its \emph{operations}, and the \emph{plan}. A requirement (contractual or regulatory) imposes operations and remains linked to the document on which it is based.

\begin{table}[ht]
\centering\small
\caption{Semantics of the main relations.}
\label{tab:rel}
\begin{tabular}{l l l c p{5.9cm}}
\toprule
Relation & Domain & Range & Card. & Meaning \\
\midrule
located in & Equipment & Location & $n{:}1$ & reference physical location \\
belongs to & Equipment & Family & $n{:}1$ & technical class (determines compatible routines) \\
groups & List & Equipment & $n{:}m$ & homogeneous set handled in the same cycle \\
comprises & Routine & Operation & $1{:}n$ & operations, with duration and frequency \\
imposes & Requirement & Operation & $n{:}m$ & contractual or regulatory obligation \\
executes & Plan & Routine & $n{:}1$ & routine carried out by the plan \\
targets & Plan & Eq.\,|\,List\,|\,Loc. & $n{:}1$ & assignment object (one mode per plan) \\
generates & Plan & Occurrence & $1{:}n$ & dated interventions derived from the anchor \\
traced by & Requirement & Source & $n{:}1$ & originating document, clause or annex \\
\bottomrule
\end{tabular}
\end{table}

\subsection{Conceptual view of interdependencies}
\begin{figure}[htbp]
\centering
\includegraphics[width=0.88\linewidth]{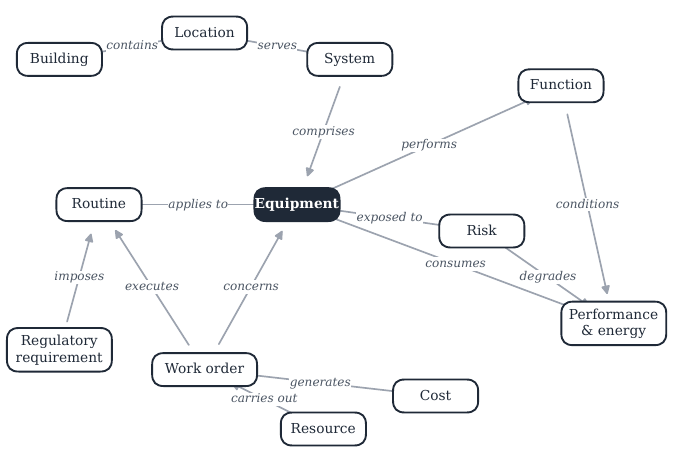}
\caption{Conceptual relations between the building, its equipment and its performance. \status{Conceptual diagram, not empirically validated}.}
\label{fig:conceptual}
\end{figure}

Figure~\ref{fig:conceptual} complements the operational graph above with a deliberately broader representation: building, systems, functions, risks, work orders and energy performance. It is a \emph{conceptual map}, not an executable ontology or a validated causal model. In particular, a ``degrades'' edge represents a dependency hypothesis to be documented and does not demonstrate a measured causal effect. This view helps convey the holistic nature of the method without going into the coverage and workload calculations.

\subsection{Temporality, provenance and status}
Each relation is a tuple
\begin{equation}
\varepsilon=(u,\ r,\ v,\ [t_0,t_1),\ \sigma,\ s),\qquad s\in\{\textsc{validated},\ \textsc{proposed},\ \textsc{to\_verify}\},
\end{equation}
where $[t_0,t_1)$ is the validity interval, $\sigma$ the source (inventory, contract, routine library, assistant proposal, engineer decision) and $s$ the status. A relation proposed by an LLM always receives the status \textsc{proposed} and becomes \textsc{validated} only after human review. This triple of metadata addresses three needs observed in practice: asset bases evolve, sources contradict each other, and automatic proposals must remain distinguishable from established facts.

\subsection{Assignment modes}
The scope of a plan $p$ is the set of equipment items $S(p)\subseteq E$ that it covers:
\begin{equation}
S(p)=\begin{cases}
\{e\} & \text{if } p \text{ targets equipment item } e,\\
\{e : e \in \ell\} & \text{if } p \text{ targets list } \ell,\\
\{e : e \sqsubseteq \lambda,\ \text{family}(e)\in F(p)\} & \text{if } p \text{ targets location } \lambda,
\end{cases}
\end{equation}
where $e\sqsubseteq\lambda$ means that $e$ is located in $\lambda$ or in one of its sub-locations, and $F(p)$ is the set of families compatible with the plan's routine. The choice of mode is a business decision: \emph{individual} assignment for critical or complex equipment, or equipment with its own due dates; \emph{list} for homogeneous items sharing a routine and a cycle; \emph{location} when the intervention is a round by zone. Reducing the number of plans is not, on its own, a justification.

\subsection{Governance invariants}
The method imposes six invariants, formalised from the rules applied in practice:
\begin{description}
\item[I1] The routine library is not modified to adjust a result (durations, frequencies, operations). Any change follows a separate process.
\item[I2] Existing identifiers (plans, lists, equipment, locations) are preserved; no identifier is invented.
\item[I3] Data from a site already processed serve as a structural template, never as data for another site.
\item[I4] Missing or ambiguous information receives the status \textsc{to\_verify}; it is neither inferred nor replaced by a default value. An unrecorded quantity is neither 0 nor 1.
\item[I5] The hours sold to the client are an explicitly requested input, never inferred from history or from the number of equipment items; they serve as a management target and never justify degrading the technical requirement.
\item[I6] Fields that the CMMS declares ``not to be filled'' remain empty for any new data.
\end{description}
% ======================== 5 COVERAGE ================================
\section{Asset coverage}
\label{sec:coverage}
\subsection{Per-operation coverage}
A definition based on the number of assigned routines is inadequate: an air handling unit (AHU) may legitimately fall under several routines (monthly checks, quarterly maintenance, annual inspection), and a single routine may be insufficient. We therefore define coverage at the level of operations.

\begin{definition}[Coverage]
Let $A^{\mathrm{req}}_e$ be the set of operations required for equipment item $e$ (derived from applicable requirements and from the reference routine of its family), $f^{\mathrm{req}}_a$ the required annual frequency of operation $a$, and $f^{\mathrm{plan}}_{e,a}=\sum_{p : e\in S(p)} f_{p,a}$ the frequency actually planned on $e$. Operation $a$ is \emph{covered} on $e$ if $f^{\mathrm{plan}}_{e,a}\ge f^{\mathrm{req}}_a$. The coverage rate of $e$ is
\begin{equation}
C_e=\frac{\sum_{a\in A^{\mathrm{req}}_e} w_a\ \mathbf{1}\!\left[f^{\mathrm{plan}}_{e,a}\ge f^{\mathrm{req}}_a\right]}{\sum_{a\in A^{\mathrm{req}}_e} w_a}\in[0,1],
\end{equation}
where $w_a>0$ weights the importance of the operation (for example, a high $w_a$ for a regulatory operation). Operation $a$ is \emph{redundant} on $e$ if at least two distinct plans schedule it and $f^{\mathrm{plan}}_{e,a}$ exceeds $f^{\mathrm{req}}_a$ without documented justification.
\end{definition}

The equipment item is then \emph{fully covered} if $C_e=1$, \emph{partially covered} if $0<C_e<1$, \emph{uncovered} if $C_e=0$, and \emph{redundant} if at least one operation is redundant. These states are not mutually exclusive: an item can be both partially covered and redundant.

\subsection{Equipment--routine correspondence}
The formula above assumes that the assigned routines are technically appropriate. In practice, this appropriateness is itself a judgement. We adopt the scale used in the field, which qualifies the correspondence between an equipment item and the routine selected:
\begin{description}
\item[\textsc{direct}] the routine is specific to the family and technology of the equipment;
\item[\textsc{generic-compatible}] a generic routine all of whose operations apply;
\item[\textsc{approximate}] the closest available routine, with identified gaps;
\item[\textsc{to verify}] insufficient information to conclude;
\item[\textsc{not covered}] no routine in the library is suitable.
\end{description}
Label similarity alone is never sufficient to establish a correspondence. The pair (correspondence, $C_e$) distinguishes \emph{analysed coverage} -- every item has received a decision -- from \emph{validated coverage} -- correspondences are \textsc{direct} or \textsc{generic-compatible} and $C_e=1$. The operational objective is to analyse 100\% of the applicable asset base, not to claim 100\% coverage.

\subsection{Example}
Table~\ref{tab:cov} illustrates the difference between a count-based definition and the per-operation definition.
\begin{table}[ht]
\centering\small
\caption{Example: count-based versus per-operation definition. \status{Constructed example}.}
\label{tab:cov}
\begin{tabular}{p{2.5cm} p{4.5cm} p{3.0cm} p{3.8cm}}
\toprule
Equipment & Assigned routines & Count-based & Per-operation \\
\midrule
AHU & monthly (filters) + annual (full inspection) & ``multiple'' (anomaly) & $C_e=1$, no redundancy \\
Electrical cabinet & generic ``enclosure'' routine without the required thermography & ``correct'' & $C_e<1$ (missing regulatory operation) \\
Fan-coil unit & identical list routine + individual routine & ``multiple'' & $C_e=1$, genuine redundancy \\
\bottomrule
\end{tabular}
\end{table}

\subsection{Visual reading of diagnostic states}
\begin{figure}[htbp]
\centering
\includegraphics[width=0.95\linewidth]{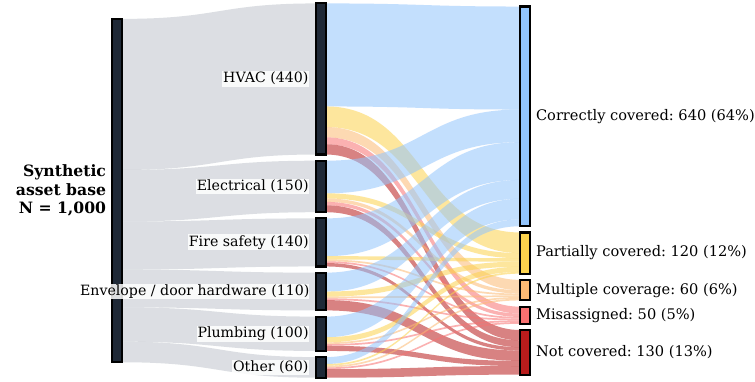}
\caption{Illustrative breakdown of a fictitious asset base into five historical diagnostic states. \status{Synthetic data, $N=1{,}000$; simplified classification distinct from the $C_e$ model}.}
\label{fig:sankey}
\end{figure}

Figure~\ref{fig:sankey} shows, as a visual reference, a synthetic flow diagram (\emph{Sankey}) of 1,000 equipment items classified into five exclusive states: ``correctly covered'', ``partially covered'', ``multiple coverage'', ``misassigned'' and ``not covered''. These states belong to an earlier, simplified representation of coverage. \textbf{They are not equivalent to the per-operation definition used in this paper}, which separates the coverage rate $C_e$, the correspondence status and redundancies that may coexist. The figure should therefore be read neither as a measurement of the asset base studied nor as a validation of the method; it only illustrates the form of an aggregated diagnostic dashboard. A real application should build the Sankey from explicitly defined mutually exclusive classes and report per-operation coverage rates separately.

% ======================== 6 WORKLOAD ================================
\section{Workload computation}
\label{sec:workload}
\subsection{Fixed and per-unit times}
The annual workload of a plan $p$ is
\begin{equation}
H_p=f_p\left(t^{\mathrm{fixed}}_p+q_p\,t^{\mathrm{unit}}_p\right)\quad[\mathrm{h/yr}],
\end{equation}
where $f_p$ is the number of annual occurrences, $q_p=|S(p)|$ the number of equipment items in the scope, $t^{\mathrm{fixed}}_p$ the time independent of the number of items (preparation, access, lockout, internal travel) and $t^{\mathrm{unit}}_p$ the time per item. Total preventive workload is $H_{\mathrm{prev}}=\sum_p H_p$.

The most frequent case in the libraries consulted is a routine duration defined for the whole assigned set: $t^{\mathrm{unit}}_p=0$ and $H_p=f_p\,d_p$, with $d_p$ the library duration. Multiplying this duration by the physical quantity is then an error. When the breakdown is not documented, invariant I1 applies: the library duration is kept and the assumption is flagged. In the field, the gap between inventory lines and quantities is significant: on one of the sites studied, the sum of quantities exceeds the number of inventory lines by a factor of about eight (§\ref{sec:field}), which makes the interpretation of the duration decisive.

\subsection{Occurrences and weekly workload}
In commercial-building CMMSs, a plan with frequency $f_p\in\{1,2,4,12\}$ is anchored by a pivot $\varphi_p=(m_p,k_p)$: an anchor month in the first cycle and a week within the month. Its occurrences fall in the weeks
\begin{equation}
o_{p,i}(\varphi_p)=\mu\!\left(m_p+i\,\tfrac{12}{f_p}\right)+k_p,\qquad i=0,\dots,f_p-1,
\end{equation}
where $\mu(m)$ is the first week of month $m$. The planning horizon comprises $T$ weeks, $w=1,\dots,T$ ($T=52$ in the synthetic benchmark; $T=53$ for site A, whose calendar year contains 53 ISO weeks). Weekly operations have a fixed load $c$ every week. The workload of week $w$ is
\begin{equation}
L_w=c+\sum_p d_p\sum_{i}\mathbf{1}\!\left[o_{p,i}(\varphi_p)=w\right].
\end{equation}

\subsection{Four quantities to distinguish}
Management distinguishes the technical workload $H_{\mathrm{tech}}$ (requirement derived from the assets and obligations), the contractual workload $H_{\mathrm{sold}}$ (hours sold), the available capacity $H_{\mathrm{cap}}$ and operating constraints (access, opening hours, co-activity, subcontractor commitments). The gap $\Delta=H_{\mathrm{sold}}-H_{\mathrm{tech}}$ is an indicator reported to the account manager; it is never absorbed by modifying routines (invariant I5).

\subsection{Corrective workload}
When the history of work requests is usable, the expected corrective workload is estimated empirically per family, $\hat H_{\mathrm{corr}}=\sum_{F}\hat n_F\,\bar t_F$, where $\hat n_F$ is the mean annual number of requests and $\bar t_F$ their mean duration. Failing that, the constant-rate model $\mathbb{E}[H_{\mathrm{corr}}]=\sum_e\lambda_e\,t_e\,\mathrm{MTTR}_e$ \citep{rausand2004} assumes independent failures during useful life and should be replaced by a Weibull law for ageing equipment. This component does not enter the preventive levelling studied below.
% ======================== 7 SCHEDULING ==============================
\section{Calendar anchoring and load levelling}
\label{sec:sched}
\subsection{Formulation}
Let $P$ be the set of plans, $\Phi_p$ the set of admissible pivots of plan $p$ (reduced to a single pivot if the occurrence is imposed, for example by a subcontracting commitment), and $a_{p,\varphi,w}=d_p\sum_i\mathbf{1}[o_{p,i}(\varphi)=w]$ the load contributed to week $w$ by pivot $\varphi$. With $y_{p,\varphi}\in\{0,1\}$, slack variables $s^+_w,s^-_w\ge0$ and the peak $M$:
\begin{align}
\min\quad & \sum_{w=1}^{T}\left(s^+_w+s^-_w\right)+\gamma\,M \label{eq:obj}\\
\text{s.t.}\quad & \textstyle\sum_{\varphi\in\Phi_p} y_{p,\varphi}=1 && \forall p\in P \label{eq:assign}\\
& L_w=c+\textstyle\sum_{p}\sum_{\varphi\in\Phi_p}a_{p,\varphi,w}\,y_{p,\varphi} && \forall w \\
& L_w-s^+_w\le L_{\max},\qquad L_w+s^-_w\ge L_{\min} && \forall w \label{eq:band}\\
& L_w\le M && \forall w \\
& y_{p,\varphi}=0 && \forall\varphi\ \text{forbidden (access windows)}.
\end{align}
Frequencies are not variables: they are fixed by the routine library and the requirements (invariant I1), so obligations cannot be degraded. The band $[L_{\min},L_{\max}]$ is a \emph{soft constraint}: violating it is penalised but does not invalidate the solution, in line with practice where the thresholds (here 25 and 45~h) are management indicators. The parameter $\gamma$ ($0.1$ in our experiments) breaks ties between solutions with the same total deviation in favour of a lower peak.

\subsection{Properties}
\begin{proposition}[Conservation]\label{prop:cons}
For any assignment $y$ satisfying \eqref{eq:assign}, $\sum_{w=1}^{T} L_w=T\,c+\sum_p f_p\,d_p=H_{\mathrm{prev}}$.
\end{proposition}
\begin{proof}
Each plan receives exactly one pivot, which generates exactly $f_p$ occurrences of duration $d_p$ within the horizon; the sum therefore does not depend on the pivot chosen.
\end{proof}
Levelling redistributes the workload; it cannot reduce it. Any reduction comes from bundling or from removing redundancies (§\ref{sec:bundling}).

\begin{proposition}[Band feasibility]\label{prop:band}
A schedule with no week outside the band exists only if $T\,L_{\min}\le H_{\mathrm{prev}}\le T\,L_{\max}$.
\end{proposition}
\begin{proof}
If $L_{\min}\le L_w\le L_{\max}$ for all $w$, it suffices to sum over the $T$ weeks and apply Proposition~\ref{prop:cons}.
\end{proof}

\begin{proposition}[Bound on the peak]\label{prop:peak}
Let $L^{\mathrm{imp}}_w$ be the load of imposed occurrences (weekly operations and single pivots). For any assignment, $\max_w L_w\ \ge\ \max\!\left(H_{\mathrm{prev}}/T,\ \max_w L^{\mathrm{imp}}_w\right)$.
\end{proposition}
\begin{proof}
The maximum exceeds the mean, which equals $H_{\mathrm{prev}}/T$ by Proposition~\ref{prop:cons}. Moreover, $L_w\ge L^{\mathrm{imp}}_w$ for all $w$, since the other contributions are non-negative.
\end{proof}
Proposition~\ref{prop:peak} explains why some weeks remain above the threshold however good the optimisation: the overload is then an input, to be handled by renegotiating the imposed commitments, not by the calendar.

\begin{remark}[Pivot granularity]
With 12 months spread over 52 weeks, four months have five weeks. If the week within the month is restricted to four values, four weeks of the year cannot receive any non-weekly occurrence and their load is reduced to $c$ plus imposed occurrences. A structural underload can therefore result from the configuration alone. In our synthetic experiments, this restriction systematically produced four weeks below the threshold; it is lifted in the results presented.
\end{remark}

\subsection{Bundling}
\label{sec:bundling}
Bundling groups interventions that share a fixed time. For $n$ interventions with the same fixed time $s$, the gain is $(n-1)\,s$. It is applied \emph{before} calendar anchoring, in three passes derived from practice: (1) removal of redundancies and double assignments; (2) grouping by list or location when it matches an actual round; (3) review of the largest contributors to the workload. The conditions are: same site or adjacent zone, same family and same skill, compatible frequencies, no operation or duration modified. Critical or regulated equipment may remain individually assigned.
% ======================== 8 AI ======================================
\section{Role of artificial intelligence}
\label{sec:ai}
\subsection{Division principle}
\begin{figure}[ht]
\centering
\includegraphics[width=\linewidth]{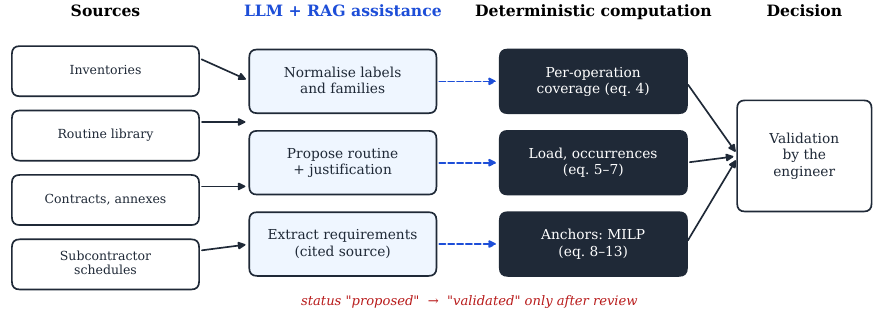}
\caption{Division of tasks between LLM assistance, deterministic computation and validation. \status{Described architecture}.}
\label{fig:archi}
\end{figure}

The method separates two types of task. \emph{Interpretation} tasks deal with heterogeneous and often textual sources: normalising labels and families, proposing a routine and justifying the correspondence, extracting requirements from a contract or annex while citing the source passage, drafting summaries. \emph{Computation and verification} tasks require an exact result: coverage, workload, occurrences, anchoring, invariant checks. The former can be assisted by an LLM; the latter are entrusted to formulas and a solver (Figure~\ref{fig:archi}). Every proposal from the LLM carries the status \textsc{proposed} and is integrated only after review by the engineer, in line with human--AI interaction guidelines \citep{amershi2019} and generative-AI risk management \citep{nist600}.

\subsection{Reference RAG architecture}
\begin{figure}[htbp]
\centering
\includegraphics[width=0.95\linewidth]{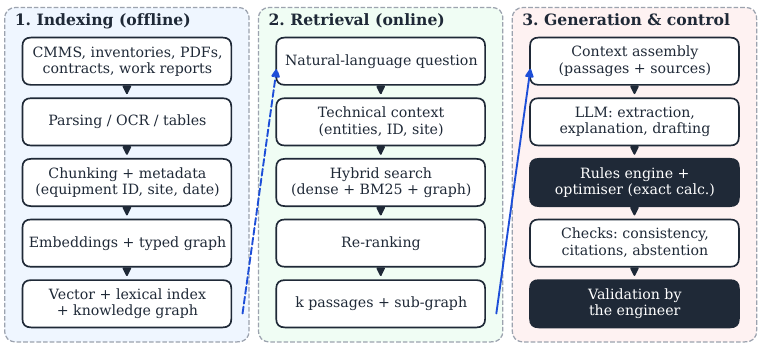}
\caption{Reference hybrid RAG architecture with human validation. \status{Conceptual architecture, not evaluated in this paper}.}
\label{fig:rag}
\end{figure}

Figure~\ref{fig:rag} presents the reference RAG architecture in three stages: offline document indexing, online retrieval, then generation and control. This is a \emph{proposed architecture}: the availability of all these components within a single deployed system is not claimed. The previous figure shows the division of tasks actually adopted in the method; this one sets out a possible future implementation, in particular for retrieving supporting passages from contracts, routines and work reports.

\subsection{Why this division}
An LLM splits text into units (\emph{tokens}), represents them as vectors and contextualises them through an attention mechanism \citep{vaswani2017},
\begin{equation}
\mathrm{Attention}(Q,K,V)=\mathrm{softmax}\!\left(QK^{\top}/\sqrt{d_k}\right)V,
\end{equation}
then generates the most probable continuation. This capability is useful for matching an inventory label (``AHU offices 2nd floor'') to a family and a routine. It guarantees neither the accuracy of a calculation, nor the existence of a source, nor regulatory compliance; plausible but unfounded outputs are a documented risk \citep{ji2023}. RAG \citep{lewis2020} reduces this risk by requiring the model to rely on retrieved passages, without eliminating it. Hence the rule: \emph{the LLM proposes, the computation is deterministic, the engineer decides}.

\subsection{Practical implementation}
\begin{figure}[ht]
\centering
\includegraphics[width=\linewidth]{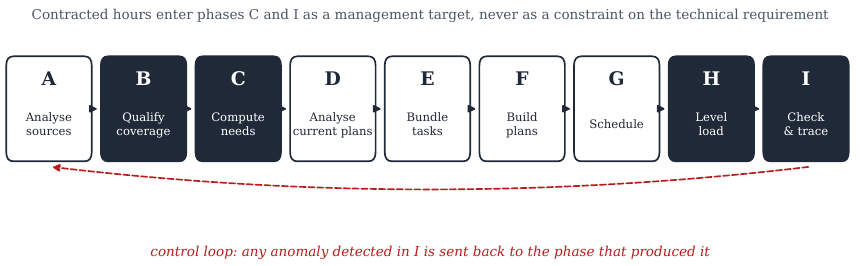}
\caption{The nine phases of the method. Dark boxes: phases producing verifiable indicators.}
\label{fig:chain}
\end{figure}

In the project described, assistance took the form of three structured instructions with distinct functions: (i) extraction of site-specific requirements from contracts and annexes, citing the source and assigning the status \textsc{to\_verify} in case of doubt; (ii) a ``multi-site engine'' running phases A to I of Figure~\ref{fig:chain} in a shared template workbook; (iii) a read-only analysis of the annual workload, without modifying the sources. Instruction (ii) requires, before any execution, asking for the hours sold and the target weekly workload (invariant I5), and restates invariants I1 to I6.

One lesson of this implementation is that the instructions themselves must be versioned and checked: a review showed that two instructions phrased the hour tolerance differently (mandatory in one, a mere target in the other). A single, versioned rule giving priority to the technical requirement is needed before any generalisation.
% ======================== 9 FIELD EXPERIENCE ========================
\section{Field experience and evaluation}
\subsection{Scope and observed anomalies}
\label{sec:field}
The project covered about fifteen inventory workbooks for commercial sites, spread across several portfolios. The workbooks had neither the same structure nor the same level of detail. The anomalies identified fall into six types: (a) confusion between inventory lines and physical quantities (on one site, about eight physical units per inventory line); (b) equipment without a routine or assigned to a routine of an incompatible family; (c) double assignments, by list and individually; (d) lump-sum durations exposed to multiplication by quantity; (e) concentrated calendar anchors; (f) workbooks from different sites showing identical totals, suggesting a copy or a shared base. The last case led to a reconciliation rule: no consolidated total is published before identifiers, contracts and versions have been checked. The values above are therefore per-file observations, not a de-duplicated inventory.

\subsection{Real schedule: simulated rebalancing of the calendar anchoring}
\label{sec:caseA}
\begin{figure}[ht]
\centering
\includegraphics[width=0.95\linewidth]{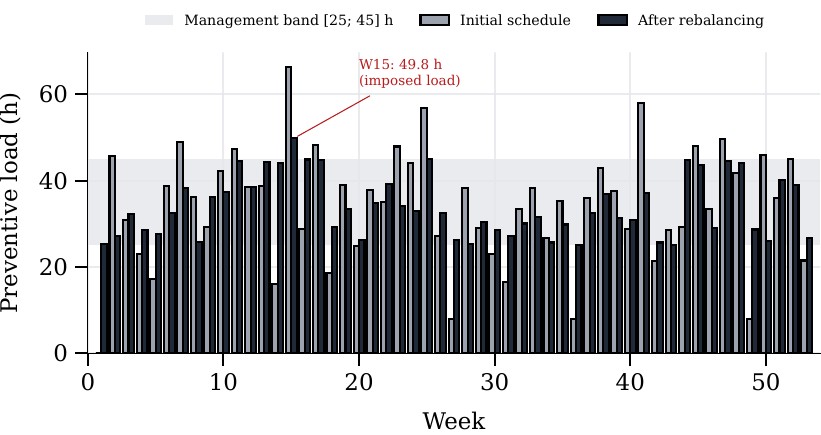}
\caption{Site A: weekly preventive workload before and after the simulated rebalancing. \status{Simulation on anonymised real data}.}
\label{fig:caseA}
\end{figure}

On a commercial site (site A), the preventive schedule over a horizon of $T=53$ weeks totalled about 1,800~h. A rebalancing was simulated in the working file according to the following rules: subcontractors' imposed intervention weeks were kept, weekly operations were kept, and the other plans were shifted in blocks consistent with their frequency. About thirty plans were shifted, by at most about ten weeks, redistributing about 230~h. The indicators, recomputed by the author from the workbook data, are given in Table~\ref{tab:caseA} and Figure~\ref{fig:caseA}.

\begin{table}[ht]
\centering\small
\caption{Site A: indicators before and after the simulated rebalancing ($T=53$ weeks). \status{Simulation on anonymised real data}.}
\label{tab:caseA}
\begin{tabular}{lrr}
\toprule
Indicator & Before & After \\
\midrule
Annual workload (h) & $\approx$1,800 & unchanged \\
Weeks $>45$~h & 11 & 1 \\
Weeks $<25$~h & 13 & 0 \\
Weeks within $[25;45]$~h & 29 & 52 \\
Weekly peak (h) & 66.3 (W15) & 49.8 (W15) \\
Weekly standard deviation (h) & 13.4 & 7.0 \\
Coefficient of variation & 0.40 & 0.21 \\
\bottomrule
\end{tabular}
\end{table}

The annual workload is strictly conserved (Proposition~\ref{prop:cons}). Week 15 remains above the threshold: its load comes from subcontracting commitments and weekly operations that could not be moved, illustrating Proposition~\ref{prop:peak}. Three caveats apply. The result is that of a simulation recorded in the working file, not a measurement of actual execution. A second analysis of the same schedule, based on a different calculation scope, found more overloaded weeks; this discrepancy, detected by the verification phase, is a reminder that a levelling indicator is meaningful only with an explicit calculation scope. Finally, this case does not measure the contribution of the LLM: the rebalancing relies on rules and computation.

\subsection{Synthetic benchmark}
\label{sec:bench}
To evaluate the anchoring component independently of a particular case, we generated 20 synthetic instances of 90 plans over $T=52$ weeks (annual, semi-annual, quarterly and monthly frequencies with probabilities 0.35, 0.25, 0.25 and 0.15; log-normal durations; 12\% imposed occurrences; fixed weekly operations; mean workload of 34~h per week, close to that of site A). Four strategies are compared: \emph{initial} (60\% of plans anchored in the first week of the month, an assumption intended to reproduce a common concentration, the rest at random); \emph{random feasible} (mean of 50 draws); \emph{greedy} (plans processed by decreasing workload, each receiving the pivot that minimises a quadratic overload score); \emph{MILP}, formulation \eqref{eq:obj}--\eqref{eq:band} solved with HiGHS \citep{huangfu2018} via SciPy \citep{virtanen2020}, with a 15~s limit per instance (about 2,200 binary variables).

\begin{table}[ht]
\centering\small
\caption{Synthetic benchmark: mean (standard deviation) over 20 instances. \status{Simulation}.}
\label{tab:bench}
\begin{tabular}{lcccc}
\toprule
Indicator & Initial & Random & Greedy & MILP \\
\midrule
Weeks outside band (/52) & 44.5 (5.0) & 23.4 (2.7) & 0.05 (0.22) & 0.0 (0.0) \\
Weekly peak (h) & 108.4 (16.6) & 64.6 (4.2) & 39.6 (3.5) & 35.8 (1.9) \\
Total deviation from band (h) & 834 (204) & 171 (37) & 0.3 (1.4) & 0.0 (0.0) \\
Annual workload & \multicolumn{4}{c}{identical for all four strategies (Proposition~\ref{prop:cons})} \\
\bottomrule
\end{tabular}
\end{table}

\begin{figure}[ht]
\centering
\includegraphics[width=0.92\linewidth]{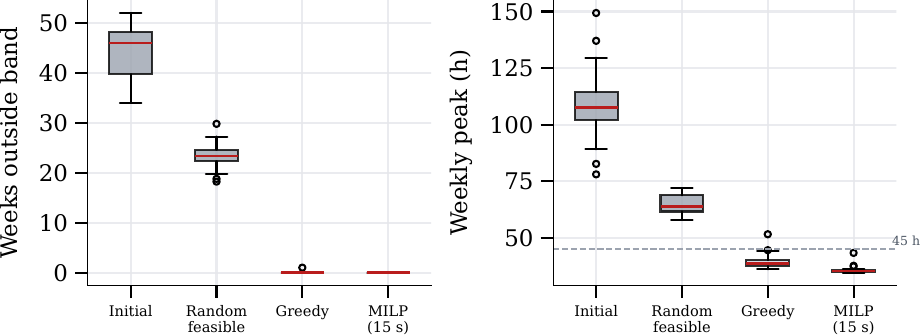}
\caption{Distribution of weeks outside the band and of the weekly peak over 20 instances. \status{Simulation}.}
\label{fig:bench}
\end{figure}

Three findings emerge (Table~\ref{tab:bench}, Figure~\ref{fig:bench}). A random feasible anchoring still leaves almost half of the weeks outside the band: levelling is not achieved by mere dispersion. The greedy heuristic places almost all weeks within the band, but fails on one instance where imposed occurrences are high. The MILP reaches the band on all instances and reduces the peak by 3.8~h on average compared with the heuristic (20 instances out of 20; exact paired Wilcoxon test, $p\approx2\cdot10^{-6}$). The solver proved optimality on 2 instances and stopped at the time limit on the other 18 (median residual optimality gap of about 3\% on the objective); the MILP figures are therefore those of the solutions returned, not of proven optima. The peak obtained nevertheless lies on average 3.3\% above the bound of Proposition~\ref{prop:peak} (at most 9.7\%). The initial strategy is more severe than the real case; it does not influence the results of the other three strategies, which do not depend on the starting configuration.
% ======================== 10 PROTOCOL ===============================
\section{Protocol for evaluating LLM assistance}
\label{sec:protocol}
The contribution of LLMs concerns interpretation tasks (§\ref{sec:ai}) and is not measured in this paper. We propose the following protocol, to be pre-registered before experimentation.

\paragraph{Tasks.} T1: assigning an equipment item's family from its label; T2: proposing the routine and the correspondence level; T3: extracting requirements from a contract with citation; T4: detecting assignment anomalies.

\paragraph{Configurations and ablation.} Table~\ref{tab:ablation} isolates the contribution of each component. Configuration A is the engineer alone, with the template workbook and the automatic checks.

\begin{table}[ht]
\centering\small
\caption{Configurations compared.}
\label{tab:ablation}
\begin{tabular}{lccccc}
\toprule
Configuration & Engineer & LLM & RAG (site sources) & Graph & Deterministic checks \\
\midrule
A & \checkmark & & & & \checkmark \\
B & \checkmark & \checkmark & & & \checkmark \\
C & \checkmark & \checkmark & \checkmark & & \checkmark \\
D & \checkmark & \checkmark & \checkmark & \checkmark & \checkmark \\
\bottomrule
\end{tabular}
\end{table}

\paragraph{Primary endpoint.} The primary endpoint, set in advance, is the F1 score of equipment--routine assignment at the operation level (T2), measured against a ground truth established by double expert annotation, with inter-annotator agreement measured by Cohen's $\kappa$ \citep{cohen1960}. Secondary endpoints are engineering time (production and review), the share of proposals accepted without modification, the share of exact citations (T3) and the number of violations of invariants I1 to I6.

\paragraph{Analysis.} Equipment items are nested within sites: observations are not independent. The primary endpoint is analysed with a mixed-effects logistic model (random effects for site and annotator). The sample size accounts for the cluster effect, $\mathrm{DEFF}=1+(m-1)\rho$, where $m$ is the mean number of equipment items per site and $\rho$ the intra-site correlation \citep{kish1965}; it is determined by simulation from a pilot study rather than fixed a priori. Multiple comparisons are corrected with Holm's method.

\paragraph{Reproducibility.} Model versions, instructions, generation parameters, document indexes and code are archived; evaluation is performed blind to the originating configuration.
% ======================== 11 DISCUSSION =============================
\section{Discussion}
\paragraph{What the paper establishes.} It provides a reproducible description of a method used in real conditions, definitions that correct misleading counting practices (coverage, workload), an exact formulation of calendar anchoring, and three properties that delimit what levelling can and cannot achieve. The real schedule and the synthetic benchmark are consistent with these properties.

\paragraph{Internal validity.} The real case is a simulation result in a workbook, without a comparison group; two analyses of the same schedule, based on different scopes, do not fully agree. The synthetic benchmark relies on generation assumptions (distribution of frequencies and durations, share of imposed occurrences) that may favour certain strategies, and the MILP was stopped at the time limit on most instances.

\paragraph{External validity.} The observations come from a single portfolio of commercial buildings, a single organisation and a single CMMS. Their transfer to other building types (healthcare, education, industry) or other operating contexts remains to be established.

\paragraph{Construct validity.} The 25--45~h band is a management indicator specific to the organisation studied, not a standard; per-operation coverage depends on the quality of $A^{\mathrm{req}}_e$, itself derived from requirements that are sometimes ambiguous.

\paragraph{Future work.} Three extensions are envisaged: evaluating LLM assistance with the proposed protocol; integrating operational data (energy consumption, alarms, work requests) to link maintenance to energy performance; and applying the method to asset portfolios with fragmented data, notably in contexts where the professionalisation of technical operations is under way. In the latter case, the value of the method is that it starts by structuring the asset reference data, which requires neither sensors nor long histories.
% ======================== 12 CONCLUSION =============================
\section{Conclusion}
Euler showed that a property of a city could depend on the structure of its bridges rather than on each of them. Maintenance plans have an analogous property: their quality depends on the links between equipment, requirements, routines, assignments and calendar. This paper has formalised a method that makes these links explicit, defines indicators that do not mislead about coverage and workload, treats calendar anchoring as an exact optimisation problem, and reserves interpretation tasks for LLMs under the engineer's control. The next step is to measure what this assistance actually contributes.

We have learned to design sustainable buildings. The next challenge is to enable them to remain so.
% ======================== DECLARATIONS ==============================
\section*{Declarations}
\paragraph{Data and code.} Industrial data (site A and §\ref{sec:field}) are presented in aggregated and anonymised form: no site, client, contract or employee can be identified, and absolute values have been rounded. They are not published. The ancillary files provided with the submission contain the benchmark code (\texttt{bench.py}), the script recomputing every figure of §\ref{sec:bench} (\texttt{stats.py}), the per-instance results (\texttt{bench.json}) and a README; they contain synthetic data only.

\paragraph{Competing interests.} The author is an employee of VINCI Energies. The views expressed are solely those of the author and do not represent the position of his employer.

\paragraph{Use of AI in preparing the manuscript.} Generative AI tools were used to assist with formatting, drafting and producing figures and code. The author has checked the content and takes full responsibility for it.

\appendix
\section{Supplementary visualisations and interpretation limits}
\label{app:visu}
The charts below are kept as \emph{reading aids} for the method, without being used as evidence of an effect on building performance. They are deliberately separated from the empirical results.

\subsection{Exploring trade-offs and energy signals}
\begin{figure}[htbp]
\centering
\begin{minipage}{0.42\linewidth}\centering
\includegraphics[width=\linewidth]{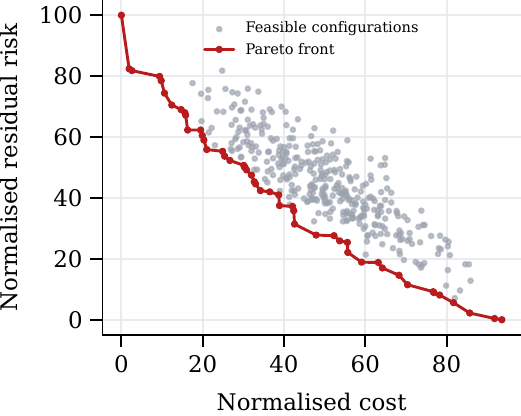}
\end{minipage}\hfill
\begin{minipage}{0.56\linewidth}\centering
\includegraphics[width=\linewidth]{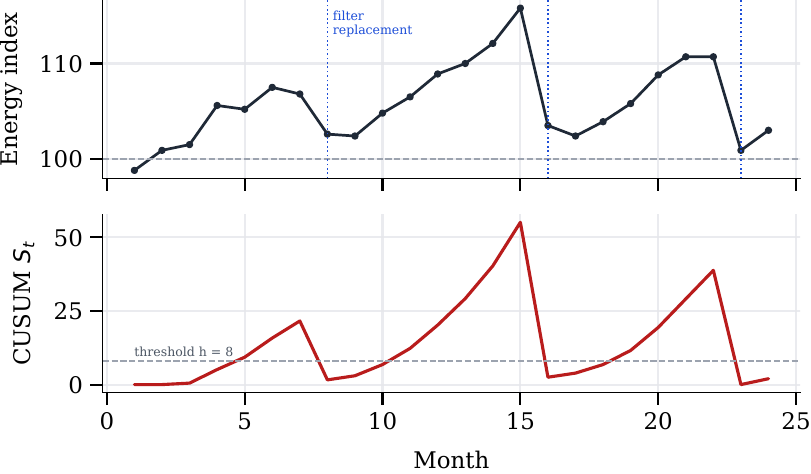}
\end{minipage}
\caption{(a) Cost--risk trade-off on fictitious configurations; (b) energy index and CUSUM on a synthetic signal. \status{Two illustrative simulations, not validated}.}
\label{fig:exploratory}
\end{figure}

Figure~\ref{fig:exploratory} brings together two exploratory visualisations from an earlier version of this work. Panel (a) shows the \emph{non-dominated front among a sample of fictitious configurations}, with no guarantee of global optimality and no calibrated cost or risk functions. Panel (b) shows a synthetic energy index and a CUSUM statistic on a signal built to simulate a drift and successive resets. \textbf{Neither chart constitutes evidence of an actual gain, of failure prediction or of a maintenance--energy causal link.} They are reproduced here as examples of visualisations that could be used once an appropriate dataset and physical model are available.

\subsection{Charts not retained as results}
The 30-year performance curves in Figure~\ref{fig:trajectory}, the cost--risk front based on arbitrary coefficients, and the CUSUM applied to a fabricated energy drift are all illustrative. The first requires a measurable definition of performance and longitudinal series for calibration; the second requires a calibrated cost and risk model; the third requires energy measurements normalised for use and weather, together with evidence of the maintenance--energy causal link. Their inclusion does not turn them into validated findings.

\bibliographystyle{plainnat}
\bibliography{references}
\end{document}